\documentclass[10pt,letterpaper]{article}

\usepackage{booktabs}
\usepackage{graphicx} 
\usepackage{pslatex}
\usepackage{apacite}
\usepackage{natbib}
\usepackage{float}

\usepackage{xcolor}
\usepackage{hyperref}
\hypersetup{
    colorlinks,
    linkcolor={red!50!black},
    citecolor={blue!50!black},
    urlcolor={blue!80!black}
}
\usepackage{amsfonts}
\usepackage{amsmath}
\usepackage{cleveref}
\usepackage{tikz}

\global\hyphenpenalty=1000

\title{Studying Mathematical Reasoning through the Gadget Game} 

\author{
Jonas Bayer$^{1}$\thanks{Correspondence to: jcb234@cam.ac.uk, jvl24@cam.ac.uk, katiemc@mit.edu} \quad
Jacob Loader$^{1}$ \quad
Katherine M. Collins$^{2,3}$ \\
Josephine Lee$^{2}$ \quad
Samuel Cheyette$^{2}$ \quad
Tracey Mills$^{2}$ \quad
Simon Frieder$^{4}$ \\
Adrian Weller$^{1}$ \quad
Joshua B. Tenenbaum$^{2}$ \quad
W. T. Gowers$^{1,5}$ \\[0.6em]
\small
$^{1}$University of Cambridge \quad
$^{2}$Massachusetts Institute of Technology\\
\small
$^{3}$Princeton University \quad
$^{4}$Fields Model Initiative \quad
$^{5}$Collège de France \\
}

\begin{document}

\maketitle

\begin{abstract}

Mathematicians regularly come up with multi-step solutions to difficult problems, formulating intermediate statements, deciding which ones to attempt to prove, and judging when to start, stop, or come back to a question. While critical to expert mathematical reasoning, such cognitive feats are not restricted to those with substantial mathematical training. What drives these and similar cognitive processes in people (and machines) across a broad range of mathematical experience? Studying mathematical reasoning is challenging, in part because of a lack of engaging yet controlled environments in which to do so. We introduce a new game---the Gadget Game---for this purpose. 
As a proof of concept, we show that any instance of the semigroup word problem can be encoded as a level, so the game can in principle express any formal statement. In practice, however, we create levels by manually translating mathematical statements; the resulting puzzles do not require in-depth mathematical knowledge and are often enjoyable to play.
This makes the game suitable for large online studies with a broad range of participants and potentially serving as an engaging environment for people to develop their own reasoning capacities. Here, we introduce the Gadget Game framework and provide an initial glimpse into some human play behaviour through a think-aloud study with two experienced mathematics students. We believe the Gadget Game is a ripe domain for interesting research in mathematical reasoning across natural and artificial intelligence. 

\end{abstract}

\section{Introduction}

Building automated theorem provers (ATPs) that can find the kinds of proofs that humans can discover has long been a challenge \citep{newell1956logic, wang1960toward, davis1962machine}, in part because our understanding of how human mathematicians come up with proofs is far from complete. While there has been substantial work concerning mathematical reasoning in domains such as elementary geometry, algebra, and numerosity \citep{anderson1995cognitive, feigenson2004core, dehaene2011number, schoenfeld2014mathematical, gilmore2018introduction, siegler1995variation}, many open problems remain (see ~\cite{zhang2023ai} for an overview). How do people search efficiently in such a huge space of possible proof moves? How do people decide what strategy to take, and when to pause, stop, and embark on a new proof strategy? How do people come up with subgoals, and if they have several subgoals, how do they decide which to tackle first?

Much work in cognitive science and AI has studied the relationship between problem structure and planning \citep{newell_simon1972human, bundy1996proofplanning, ghallab2004planning, callaway2022rational, ho2022people}. However, the proof-discovery strategies and the processes that drive the reasoning of experienced mathematicians, as well as ``everyday'' reasoners (who could become mathematicians with training), are still poorly understood. 

One challenge when it comes to studying mathematical reasoning is to come up with tasks that others find enjoyable to take part in. A task that is too explicitly mathematical will be found intimidating by non-experts. At the other end of the scale it is difficult to design reasoning tasks that pose an interesting challenge to experienced mathematicians, but don't rely on very niche knowledge that inhibits comparing results among participants. How can we study many of the key skills underlying what we see as good mathematical reasoning in a way that  will appeal to and motivate a wide range of participants? 

\emph{Games}, especially those that can be played in lab or on device, have been a ripe ground for studying many aspects of human cognition in a way that taps into participants' internal motivation~\citep{cleveland1907psychology, gobet2004moves, rafferty2014optimally, lake_ullman_tenenbaum_gershman_2017, allen2024using}. The study of human cognition through games has helped us understand elements of human problem solving ~\citep{newell_simon1972human, crowley1993flexible, olieslagers2024}, the development of expertise~\citep{van2023expertise}, collaboration and competition~\citep{camerer2004cognitive,kleiman2016coordinate, zhu2024capturing}, and even what drives our judgements about whether a new game (or problem) is fair or fun before we play it~\citep{collins2025people}. 

Next to games being designed directly for cognitive study, there is a wide range of games that have been developed with mathematical education in mind, covering the entire range from learning basic arithmetic to understanding the rules of mathematical logic as it occurs in university mathematics curricula. An example of the latter is the \emph{Incredible Proof Machine}~\citep{incredible-proof-machine} which was designed to introduce high school students to basic concepts in logic. The \emph{Natural Number Game}~\citep{lean_nng}, targeted at university students, aims at introducing players to proving in the Lean proof assistant. 

In this work, we aim to exploit the appeal of games by introducing a new puzzle game, which we call the Gadget Game\footnote{\url{https://gadget-game.com}}, that can be used to study the proof construction process. In this article, we describe the first version v1.0.0 of our game.\footnote{\url{https://github.com/Human-Oriented-ATP/gadget-game/releases/tag/v1.0.0}} We create a large number of puzzles by encoding mathematical problems into the language of the game, but this is not at all evident from looking at the puzzle. Next to this, our current set of 140 puzzles also includes a small subset of about 10 problems that were created directly thinking about the Gadget Game without an underlying mathematical domain. We arrange a selection of the puzzles into a series of progressively challenging levels of the game. This initial difficulty grading is based on our own experience playing the game; it could easily be adjusted at a later point once a larger set of play data is available. Such a curriculum allows us to study mathematicians' and non-mathematicians' problem-solving abilities and styles over a graded range of difficulties -- and to study how and when participants do or do not persist.

We created the game as an interdisciplinary team of experienced mathematicians and ATP researchers, AI practitioners, and cognitive scientists and are motivated to study it from the various perspective of our fields of expertise: performing cognitive study of expert mathematicians and non-experts alike, comparing hand-crafted solver algorithms, classical ATPs and LLMs as well as zooming in on specific parts of the reasoning process (e.g. backwards vs. forwards reasoning). We give a more extensive list of questions which we would like to study (and encourage others to study) based on our Gadget Game framework in \Cref{sec:discussion-future-work}. 

\section{The Gadget Game}

The original idea behind the game was to understand better the task facing a computer when it solves a mathematical problem purely syntactically. To that end, we designed a way of encoding mathematical problems in an equivalent form that stripped them of their semantic content and kept just their syntactic form. For example, if the underlying mathematical problem involves addition this would be represented by a particular ``cell'' in the game (we explain this terminology below) and the relevant properties of addition would be represented through ``gadgets'' that include the cell representing addition. 

The resulting puzzles are such that an experienced mathematician who knows the proof on which a puzzle is based is not able to use this knowledge. Instead they have to solve the problem from scratch using only a few abstract hypotheses and deduction rules without access to their common intuitions. Thus, the encoding process may make the problems significantly harder for mathematicians. However, it also has the effect that the game can be played and enjoyed by people who have no knowledge of advanced mathematics or logic. This makes it possible to study how humans with different levels of mathematical expertise go about solving challenging mathematical problems. It is thus an excellent domain in which to conduct a range of interesting cognitive science work: studying novices and experts alike, and looking at differences in problem-solving strategies between people with and without extensive mathematical training (cf. \Cref{sec:discussion-future-work}).

We note that in our mathematical experience, which we believe many fellow mathematicians to share, it is crucial to develop good intuitions about the objects one is working with. With the Gadget Game, we want to primarily focus on studying the situation when such intuitions are not yet available. For example, this can be the case when one learns about a new field or a new definition: a priori, one manipulates a purely syntactic object and then starts to associate meaning to it step-by-step.

\subsection{The rules of the game}
To illustrate how the game functions, we now give a simple example of a Gadget Game puzzle. If instead of reading a description the reader prefers to learn the rules of the game interactively we invite them to work through a short tutorial that is available online.\footnote{\url{https://gadget-game.com}}
\begin{figure}
    \centering
    \includegraphics[width=0.45\textwidth]{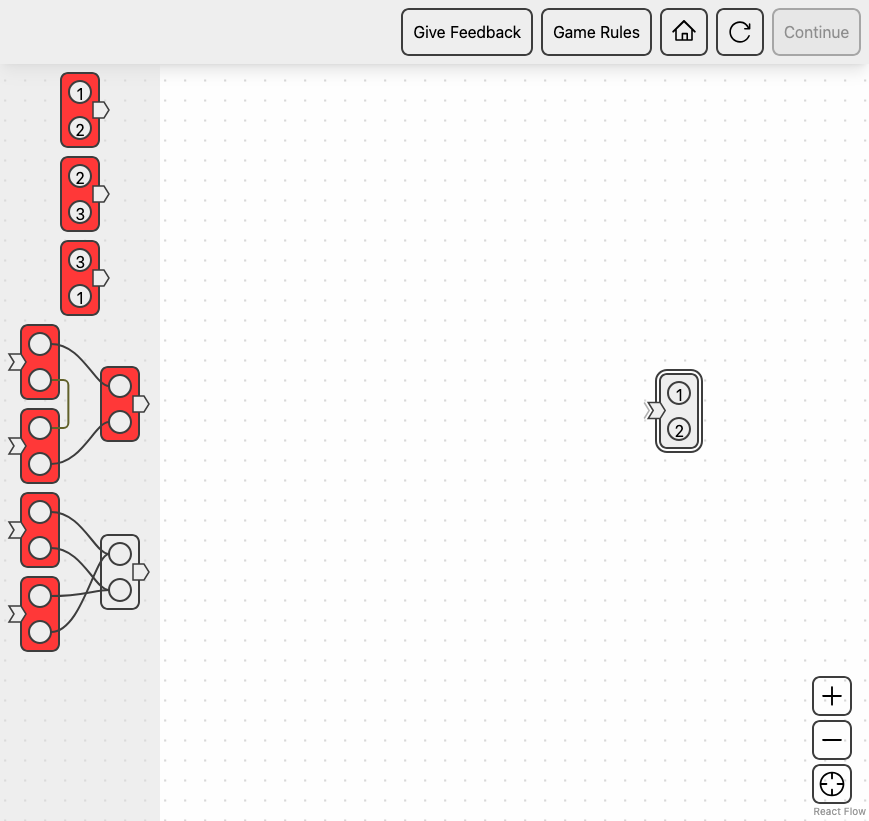}
    \hspace{0mm}\vline\hspace{0mm}
    \includegraphics[width=0.45\textwidth]{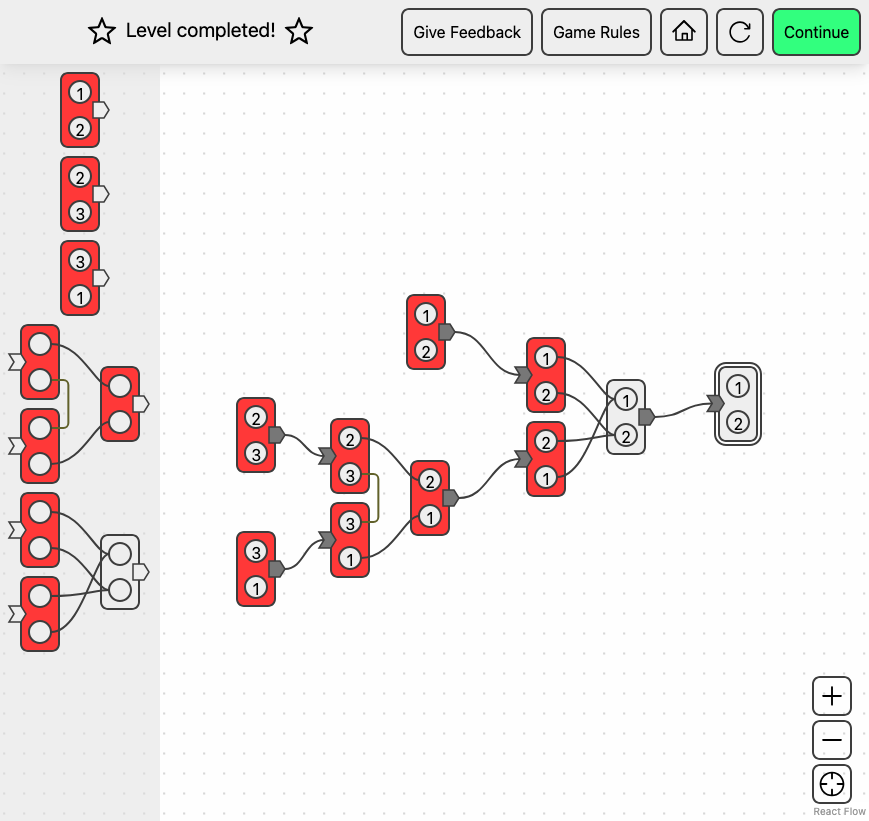}
    \includegraphics[width=0.91\textwidth]{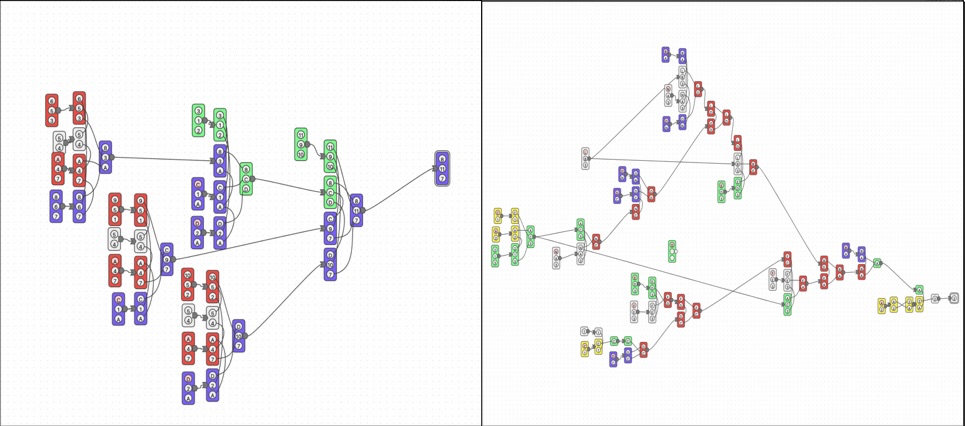}
    \caption{A simple unsolved and solved Gadget Game puzzle (top) and two more complex solved puzzles (bottom).}
    \label{fig:game-example}
\end{figure}

The top row of Figure~\ref{fig:game-example} displays some screenshots of the game. At the top, a menu bar provides buttons to access a menu with gameplay instructions, to restart the level or to proceed to the next level after solving the current one. On the left, the grey area, known as the \emph{gadget shelf}, contains various gadgets, while the white area on the right, called the \emph{construction area}, initially holds a single gadget known as the \emph{goal gadget}. Each gadget is made up of \emph{cells}, which contain \emph{slots} represented by circles, and each cell is either an \emph{input cell} or an \emph{output cell}. The objective of the game is to construct a valid diagram using the gadgets from the shelf, ensuring that the goal gadget is included. To achieve this, players can perform the following key actions:
\begin{enumerate}
    \item Add a gadget from the shelf to the construction area via drag and drop (note that it is possible to add multiple copies of the same gadget). 
    \item Make a connection between the output cell of a gadget in the construction area and an input cell of another gadget. Both cells must be of the same colour and size.
    \item Remove a gadget or connection in the construction area. 
\end{enumerate}
It is also possible to reposition gadgets that have been added previously and to pan and zoom the construction area. A diagram is \emph{complete} if every input cell is connected to an output cell, and vice versa. The aim of each puzzle is to create a complete diagram that includes the goal gadgets.

What makes the game interesting and challenging is that connecting gadgets has a side effect: some cells contain slots with numbers, and when such a cell is connected to another cell, those numbers are inserted into the corresponding slots in the other cell. A gadget with more than one cell has links between some of its slots: if a slot is filled with a number, then any slot linked to it is filled with the same number. If this propagation of numbers leads to a conflict---that is, to a slot that needs to be filled with two different numbers---then the insertion fails, and the connection is marked as invalid. 

\begin{figure}[ht]
  \centering

\definecolor{cellred}{HTML}{ff3838}
\definecolor{cellpink}{HTML}{ffcccc}
\definecolor{slotgray}{HTML}{eeeeee}
\definecolor{connectedgray}{HTML}{777777}
\definecolor{intraconn}{HTML}{61612a}
\definecolor{conflict}{HTML}{d00000}

\begin{tikzpicture}[
    x=1pt, y=-1pt, scale=0.28,
    cell/.style={draw=black, line width=0.9pt, rounded corners=2.5pt},
    slot/.style={draw=black, line width=0.7pt, fill=slotgray},
    value/.style={font=\sffamily\fontsize{6}{7}\selectfont},
    link/.style={line width=0.9pt},
    connector/.style={draw=black, line width=0.5pt, fill=slotgray, line join=miter},
    connected/.style={fill=connectedgray},
    fadedconnected/.style={fill=connectedgray!45!white},
    faded/.style={draw=black!45},
    otherbox/.style={draw=black!45, line width=0.6pt, dash pattern=on 2pt off 1.5pt, rounded corners=3pt},
    bench/.style={fill=black!5, rounded corners=4pt},
    badring/.style={draw=conflict, line width=1.1pt},
    bad/.style={draw=conflict, line width=1.1pt, dash pattern=on 2.5pt off 2pt},
    fval/.style={font=\fontsize{6}{7}\selectfont, anchor=north},
    note/.style={font=\fontsize{6}{7}\selectfont, text=black!65, anchor=north, inner sep=1pt},
    panel/.style={font=\footnotesize, anchor=north},
  ]

  \def\depgadget#1#2#3#4#5{
    \begin{scope}[shift={(#1,#2)}]
      \draw[cell, fill=cellred] (5,5) rectangle (43,79);
      \draw[slot, fill=cellpink] (24,24) circle (13) node[value] {#3};
      \draw[slot] (24,60) circle (13) node[value] {#4};
      \draw[connector, #5, shift={(34,32)}] (3,2) -- (14,2) -- (19,10) -- (14,18) -- (3,18) -- cycle;
    \end{scope}}
  \def\othercell#1#2#3#4#5{
    \begin{scope}[shift={(#1,#2)}]
      \draw[cell, faded, fill=cellred!45!white] (5,5) rectangle (43,79);
      \draw[slot, faded, fill=slotgray!45!white] (24,24) circle (13) node[value, text=black!45] {#3};
      \draw[slot, faded, fill=slotgray!45!white] (24,60) circle (13) node[value, text=black!45] {#4};
      \draw[connector, faded, #5, shift={(-12,32)}] (10,10) -- (5,2) -- (17,2) -- (22,10) -- (17,18) -- (5,18) -- cycle;
    \end{scope}}
  \def\connection#1#2#3#4#5{
    \draw[link, #1] ({#2+53},{#3+42}) .. controls ({(#2+#4+51)/2},{#3+42}) and ({(#2+#4+51)/2},{#5+42}) .. ({#4-2},{#5+42});}
  \def\ring#1#2#3{\draw[#1] ({#2+24},{#3+24}) circle (18);}
  \def\onebox#1#2{\draw[otherbox] ({#1-16},{#2-8}) rectangle ({#1+82},{#2+92});}
  \def\twobox#1#2{\draw[otherbox] ({#1-16},{#2-8}) rectangle ({#1+82},{#2+\rowbot+92});}
  \def\sharedx#1#2{\draw[link, intraconn!45!white, rounded corners=2.5pt]
    ({#1+35},{#2+24}) -- ({#1+60},{#2+24}) -- ({#1+60},{#2+\rowbot+24}) -- ({#1+35},{#2+\rowbot+24});}
  \def\bench#1#2{\fill[bench] (#1,-25) rectangle (#2,{\rowbot+122});}

  \def\rowtop{0} \def\rowbot{180}
  \def\fy{82}          
  \def\ly{\rowbot+130} 

  \begin{scope}[shift={(30,0)}]
    \bench{-30}{191}
    \depgadget{0}{\rowtop}{}{}{}
    \othercell{95}{\rowtop}{}{2}{}
    \onebox{95}{\rowtop}
    \depgadget{0}{\rowbot}{A}{1}{connected}
    \othercell{95}{\rowbot}{A}{1}{fadedconnected}
    \onebox{95}{\rowbot}
    \connection{}{0}{\rowbot}{95}{\rowbot}
    \node[fval] at (24,{\rowbot+\fy}) {$f(1){=}A$};
    \node[panel] at (80.5,\ly) {(a)};
  \end{scope}

  \draw[->, black!45, line width=0.8pt] (227,{(\rowbot+97)/2}) -- (245,{(\rowbot+97)/2});

  \begin{scope}[shift={(333,0)}]
    \bench{-84}{246}
    \depgadget{0}{\rowtop}{B}{2}{connected}
    \othercell{95}{\rowtop}{B}{2}{fadedconnected}
    \onebox{95}{\rowtop}
    \connection{}{0}{\rowtop}{95}{\rowtop}
    \node[fval] at (24,\fy) {$f(2){=}B$};
    \node[note] at (81,{\fy+30}) {(new letter, as $A$ is taken)};
    \depgadget{0}{\rowbot}{A}{1}{connected}
    \othercell{95}{\rowbot}{A}{1}{fadedconnected}
    \onebox{95}{\rowbot}
    \connection{}{0}{\rowbot}{95}{\rowbot}
    \node[fval] at (24,{\rowbot+\fy}) {$f(1){=}A$};
    \node[panel] at (81,\ly) {(b)};
  \end{scope}

  \begin{scope}[shift={(637,0)}]
    \bench{-30}{206}
    \sharedx{110}{\rowtop}
    \depgadget{0}{\rowtop}{B}{2}{connected}
    \othercell{110}{\rowtop}{A}{2}{}
    \depgadget{0}{\rowbot}{A}{1}{connected}
    \othercell{110}{\rowbot}{A}{1}{fadedconnected}
    \twobox{110}{\rowtop}
    \connection{bad}{0}{\rowtop}{110}{\rowtop}
    \connection{}{0}{\rowbot}{110}{\rowbot}
    \ring{badring}{110}{\rowtop}
    \node[fval] at (24,\fy) {$f(2){=}B$};
    \node[fval] at (24,{\rowbot+\fy}) {$f(1){=}A$};
    \node[panel] at (88,\ly) {(c)};
  \end{scope}

  \begin{scope}[shift={(901,0)}]
    \bench{-30}{206}
    \sharedx{110}{\rowtop}
    \depgadget{0}{\rowtop}{A}{1}{connected}
    \othercell{110}{\rowtop}{A}{1}{fadedconnected}
    \depgadget{0}{\rowbot}{A}{1}{connected}
    \othercell{110}{\rowbot}{A}{1}{fadedconnected}
    \twobox{110}{\rowtop}
    \connection{}{0}{\rowtop}{110}{\rowtop}
    \connection{}{0}{\rowbot}{110}{\rowbot}
    \node[fval] at (24,\fy) {$f(1){=}A$};
    \node[fval] at (24,{\rowbot+\fy}) {$f(1){=}A$};
    \node[panel] at (88,\ly) {(d)};
  \end{scope}
\end{tikzpicture}
    \caption[Dependent gadgets.]{Two copies of the dependent gadget \texttt{r(f(X), X)} in one diagram. Dashed boxes show input cells of other gadgets. (a)~The upper copy is not connected yet, so both of its slots are empty. The lower copy is connected to a cell \texttt{r(X, 1)}: its second slot becomes~1, and its pink slot shows the letter~A, which propagates to~X. (b)~Connecting the upper copy to \texttt{r(X, 2)} fills it with~2. Since A is already taken, the pink slot gets a new letter, B. (c)~A gadget with input cells \texttt{r(X, 2)} and \texttt{r(X, 1)} needs the same letter in both, but $f(1) = A$ and $f(2) = B$, so the second connection fails. (d)~If both cells contain~1 instead, \texttt{r(X, 1)} and \texttt{r(X, 1)}, both dependent gadgets compute $f(1) = A$, so the letters agree and both connections work.}
  \label{fig:dependent-gadgets}
\end{figure}
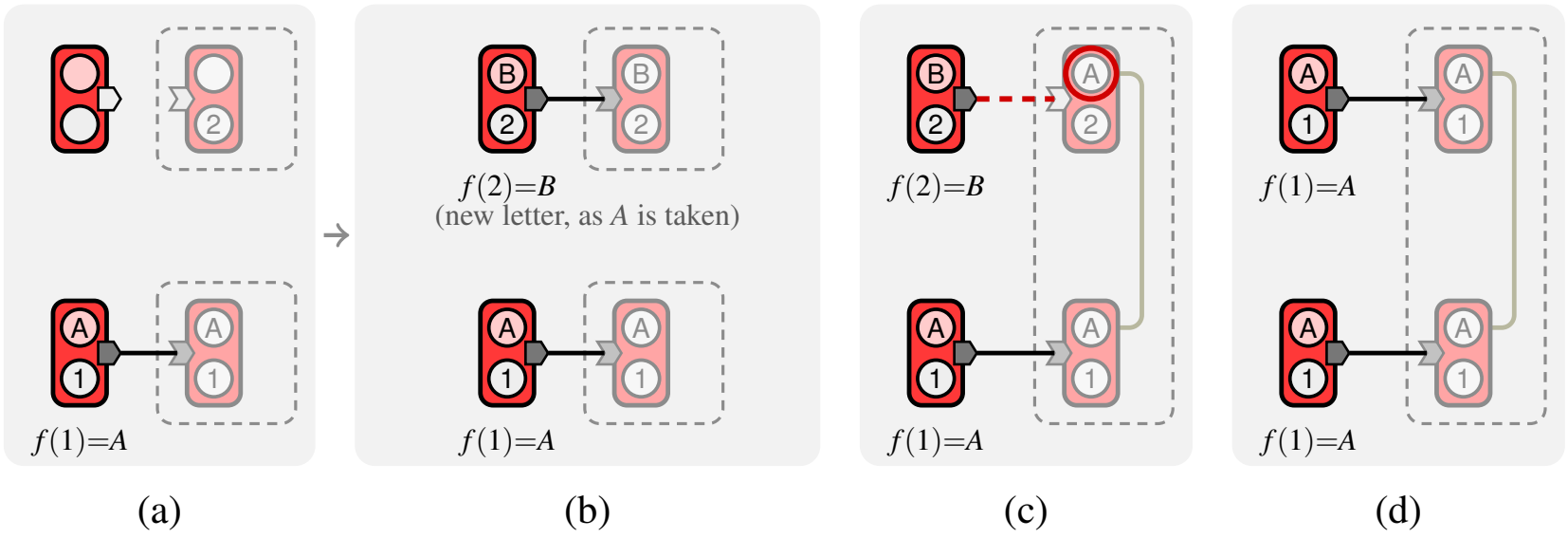

Certain gadgets, which we call \emph{dependent gadgets}, introduce an additional layer of complexity. A dependent gadget has a cell with a slot coloured pink, which will be filled by a letter that depends on the numbers present in the other slots. These letters are propagated to connected cells in the same way as numbers. The letter value in a dependent gadgets is uniquely determined by the other numbers in the cell, reflecting the properties of a mathematical function. This leads to the following challenge: if the numbers in a dependent gadget change, the letter in the pink slot may also change, affecting the entire network of connected gadgets. Some examples of game situations involving dependent gadgets can be seen in \Cref{fig:dependent-gadgets}.

We remark that these rules, which can be hard to follow from a verbal description, are visually intuitive: participants in our initial experiments have typically been very quick to understand how the propagation of numbers between gadgets works. 

\subsection{Translating a mathematical problem into a Gadget Game puzzle}\label{subsec:translating}
As already mentioned, the levels in the Gadget Game as we have created them here are obtained by translating mathematical problems into a specific format. Note that it is also possible to create new levels in different ways: one can generate levels in a random fashion, or a human can design a level manually thinking directly about gadgets without any underlying mathematics. However, since we are interested in studying problems from mathematics we focus on translating those. 

Let us illustrate the translation process with a simple example. 

Consider the problem of proving that for any three sets \( A, B, \) and \( C \), if \( A \subseteq B \), \( B \subseteq C \), and \( C \subseteq A \), then \( A \) and \( B \) must be equal. This implication can be shown using just the transitivity and antisymmetry of set inclusion:
\begin{align}
    \label{eq:subset-trans}
    X \subseteq Y \land Y \subseteq Z &\implies X \subseteq Z, \\
    \label{eq:subset-antisymm}
    X \subseteq Y \land Y \subseteq X &\implies X = Y.
\end{align}
By applying \eqref{eq:subset-trans} to the hypotheses \( B \subseteq C \) and \( C \subseteq A \), we obtain \( B \subseteq A \). Then, using \eqref{eq:subset-antisymm} together with the hypothesis \( A \subseteq B \), we conclude that \( A = B \).

To translate this into a Gadget Game puzzle, we note that the problem involves two binary relations: set inclusion and equality. We introduce predicates \( r(\cdot, \cdot) \) and \( w(\cdot, \cdot) \) to represent these relations, respectively. Here \( r \) stands for ``red" and \(w\) for ``white"; these are the colours of the cells that will represent the predicates in the game. Replacing the letters \(A\), \(B\) and \(C\) by numbers \(1\), \(2\) and \(3\), which we think of merely as symbols rather than as numbers, we can express the problem as follows:

\begin{equation} \label{eq:set-example}
\begin{split}
r(1, 2),\quad r(2,3), &\quad r(3,1) \\
r(X, Y) \land r(Y, Z) &\implies r(X, Z) \\
r(X, Y) \land r(Y, X) &\implies w(X, Y) \\
\text{goal: } w(1, 2)&
\end{split}
\end{equation}

For example, \(r(2,3)\) is our encoding of the hypothesis \(B\subseteq C\), the two implications are the transitivity and antisymmetry properties, and the goal \(w(1,2)\) stands for the statement \(A=B\). Note that the numbers \(1,2\) and \(3\) are referring to fixed objects, whereas the letters \(X,Y\) and \(Z\) are variables that will at some stage be instantiated as numbers.

If expressed in an appropriate Prolog-inspired syntax, these formulas can be parsed by the game and converted into a puzzle. The example above yields the puzzle depicted on the top row of \Cref{fig:game-example}: the five gadgets in the gadget shelf correspond to the first five items in \eqref{eq:set-example}, while the goal gadget represents the target statement \( w(1,2) \).

Consider now the effect of taking the bottom gadget on top of \Cref{fig:game-example} and connecting its output cell to the goal gadget (which consists of a single input cell). The slots of the output cell will be filled with a 1 and a 2 (from top to bottom), the top red cell will then also be filled with a 1 and a 2, while the bottom red cell will be filled with a 2 and a 1. In mathematical terms, this shows that in order to prove that \(A=B\), it is sufficient to prove that \(A\subseteq B\) and \(B\subseteq A\). Thus, the propagation of numbers is equivalent to instantiating the antisymmetry property with the particular values \(A\) and \(B\), and the connection we have just made is a form of backwards reasoning.\footnote{The Gadget Game puzzle from this example can be played interactively here: \url{https://gadget-game.com/public-v0/game/t_e10}.}

\paragraph{An example involving dependent gadgets.} In the process of constructing a mathematical proof, one often creates new terms by applying operations to existing terms. For example, if we are asked to prove a fact about sets \(A\) and \(B\), it might be necessary to involve the intersection \(A\cap B\) even if neither the goal nor any of the hypotheses mention it. In a mathematical proof one simply writes down the term \(A\cap B\). To translate this action into part of a gadget-game puzzle, we begin by introducing a predicate \(g\), where \(g(C,A,B)\) means \(C=A\cap B\). We then add to our list of statements the statement
\begin{equation}
    \forall A,B\ \exists C\ g(C,A,B).
\end{equation}
In the Gadget Game, such a constructive process is represented as a gadget (green in this case) consisting of a single output cell with three slots, the top one of which is pink. When this is connected to an input cell, the pink slot is filled with a letter rather than a number. This letter depends on the numbers in the other slots and propagates in the usual way: the game uses a unification algorithm to fill in letters in such a way that two letters in pink slots are the same if and only if they belong to dependent gadgets of the same type and their cells have the same numbers in the other slots.

The presence of pink slots makes the language implicit in the Gadget Game much more expressive and makes it possible to encode a much wider variety of mathematical problems. 

Despite this, the Gadget Game language has its limitations. For example, if we want to express the hypothesis that a certain binary operation \(\circ\) is associative, then we create a ternary predicate \(b\), where \(b(X,Y,Z)\) means \(X=Y\circ Z\), and then introduce the axioms
\begin{equation}
    b(U,X,Y)\wedge b(V,U,Z)\wedge b(W,Y,Z)\implies b(V,X,W)
\end{equation}
and
\begin{equation}
    b(W,Y,Z)\wedge b(V,X,W)\wedge b(U,X,Y)\implies b(V,U,Z)
\end{equation}
which are converted into two gadgets, each of which consists of four cells of three slots. The reason for such a cumbersome representation is that equality is not yet well-supported by the Gadget Game. The same is true of other common aspects of mathematical language such as negation, disjunction, alternations of more than one or two quantifiers, and induction. In practice this means that the problems that can be conveniently used to create Gadget Game puzzles are quite simple, but since the encoding makes them harder, this does not stop the puzzles being satisfying to solve. We hope to make the Gadget Game more mathematically expressive in future work. 

Note that if the given mathematical problem can be solved and has been encoded correctly then it is always going to be possible to solve the corresponding Gadget Game puzzle. However, it is also possible to encode unsolvable problems---this allows us to use the game not just for \emph{how} humans search for proofs, but also their perception about what constitutes a provable statement. 

\subsection{Mathematical properties of the game}
Despite the limitations just discussed, the Gadget Game is in fact quite expressive. This can be shown by a sequence of translations. Assuming a fixed logical system and axiomatic basis (we make this more precise below), one can translate the statement ``formula $\varphi$ has a mathematical proof'' into an equivalent Gadget Game level. That is, the level can be solved if and only if $\varphi$ has a proof. Furthermore, a solution to the Gadget Game level can be translated into a proof of $\varphi$. 

To prove this equivalence we proceed by first encoding the statement that $\varphi$ has a proof into a Turing machine. Whether the Turing machine halts can then be translated into a semigroup word problem. Finally, we will show that the Gadget Game can encode word problems for a given semigroup.

The reason that this equivalence does not contradict what we said above is that the encoding is a triple encoding: first of the mathematical problem as a Turing machine, then an instance of the word problem, and then a Gadget Game puzzle. One effect this has is significantly increasing the complexity of the problem, obscuring the useful structures present in the problem. What one cannot do with a complicated mathematical problem is directly represent its solution as a valid gadget diagram. Note that in this work we only use semigroups for a theoretical argument; virtually all problems which we have manually translated so far follow the process outlined in \Cref{subsec:translating}.

\paragraph{From logic to Turing machines.} We start by noting that proof checking is typically a deterministic operation. For example, Metamath can be used as an algorithm to verify proofs in first order logic that use the Zermelo Fraenkel axioms of set theory. One can therefore construct a Turing machine $M$ which does the following: it takes as input a formula $\varphi$ and enumerates all possible proofs until one of them is accepted. If $\varphi$ has no proof then the machine runs forever, but if there exists a proof it is eventually going to be found in the enumeration. In other words, $\varphi$ has a proof if and only if $M$ halts on input $\varphi$. Note that this observation only relies on the property that proof checking is deterministic; the same reasoning could be applied to other logical foundations. 

\paragraph{From Turing machines to semigroup word problems.}
Next, we note that the condition ``Turing machine $M$ halts on $\varphi$'' can be encoded as a word problem for a specific semigroup $S_M$. Such a semigroup was first constructed by Emil Post~\citep{Post1947Thue}, a more modern account can be found in the book by Davis and Weyuker~\citep{davis1983computability}. 

\paragraph{From the word problem to the Gadget Game.} 
Finally, we explain how to encode an instance of the word problem for semigroups into the Gadget Game. For the sake of brevity, we will skip proving that the encoded problem is in fact equivalent. We provide more details than in the previous steps involving Turing machines since the Gadget Game is a new theoretical framework. 

Let $\Sigma$ be a finite set of symbols and denote the set of words that can be formed from $\Sigma$ as $\Sigma^*$. Let $S$ be a semigroup of words in $\Sigma$ generated by relations $r_1, \ldots, r_n$. The word problem for semigroups asks: given $w_1, w_2 \in \Sigma^*$, are they the same element in $S$?

To represent any particular instance of this problem in the Gadget Game we can proceed as follows. First, we note that stating the word problem can be done with a single predicate: we define $C(w_1, w_2, w_3)$ to mean that $w_1$ is the concatenation of $w_2$ and $w_3$. Writing equalities that involve more than one occurrence of the concatenation operator can be done by introducing auxiliary words. 

We now provide the precise list of Gadget Game axioms that encode the given instance of the word problem. First, we define that $0$ in the game should denote the empty word and add the axioms
\begin{equation}
C(a, 0, a) \quad \text{ and } \quad C(a, a, 0) \, .
\end{equation}

We want it to be possible to represent the concatenation of any two given words $w_1, w_2$. That is we also add an axiom $\forall a, b. \; \exists x. \; C(x, a, b)$, corresponding to a dependent gadget. 

The property of $C$ that remains to be stated is associativity. To say that $a(bc) = (ab)c$, we can introduce auxiliary words $d=bc$, $e=ab$ and $f=ec$ and can then write associativity as the following Horn clause:
\begin{equation}
C(d, b, c) \land C(e, a, b) \land C(f, e, c) \implies C(f, a, d) \, .
\end{equation}
Moreover, we add the symmetric version (using $g=ad$)
\begin{equation}
C(d, b, c) \land C(e, a, b) \land C(g, a, d) \implies C(g, e, c) \, .    
\end{equation}

This finishes the axiomatization of the concatenation operator. We now continue with the semigroup relations. Without loss of generality, we can assume that $\Sigma = \{ 1, 2, \ldots, n \}$, i.e. the symbols in the alphabet are just given as natural numbers. These will be encoded in the game as values in the slots $1, 2, \ldots, n$. We can then start to build up the words appearing in the relations $r_1, \ldots, r_n$ recursively. For any substring $ab$ appearing in the relation, we fix a new natural number $k$ (that hasn't been used yet) and add an axiom $C(k, a, b)$ where $a, b$ are the natural number representatives. This yields natural numbers for representing all words of length one or two. We can then proceed iteratively to construct longer words until all of the words appearing in the relations $r_1, \ldots, r_n$ have been encoded. This allows us to write down all of the relations in terms of gadgets. 
This finishes the axiomatization of the concatenation operator. We now continue with describing how to add the relations that are specific to a given instance of the word problem. Without loss of generality, we can assume that $\Sigma = \{ 1, 2, \ldots, n \}$, i.e. the symbols are just written as natural numbers. These will be encoded in the game as values in the slots $1, 2, \ldots, n$. We can then start to build up the words appearing in the relations $r_1, \ldots, r_n$ recursively. For any substring $ab$ appearing in the relation, we fix a new natural number $k$ (that hasn't been used yet) and add an axiom $C(k, a, b)$ where $a, b$ are the natural number representatives. This yields natural numbers for representing all words of length one or two. We can then proceed iteratively to construct longer words until all of the words appearing in the relations $r_1, \ldots, r_n$ have been encoded. This allows us to write down all of the relations in terms of gadgets. 

We can apply the same process to the words $w_1, w_2$ whose equality we need to decide which yields two numbers $n_1, n_2$ corresponding exactly to $w_1, w_2$. Finally, we can state the goal as $C(n_1, n_2, 0)$ which completes the encoding. 

\subsection{Implementation}
We have implemented\footnote{\url{https://github.com/Human-Oriented-ATP/gadget-game}} the Gadget Game as a web app which makes it easy to use for running large studies. New levels can be created using an easy to learn Prolog-inspired syntax (the folder \texttt{problems} in the repository). Moreover, many features can be customized through configuration files that also provide support for A/B testing.
In addition, the game includes an intuitive tutorial that teaches the rules of the game to new players. 

On a technical level, the Gadget Game is a React web app written in TypeScript using Node.js as a backend. A PostgreSQL database is used for storing the player's interactions with the game. These can later be downloaded and analysed using a Gadget Game analysis library in Python. 

\section{Initial ``think aloud'' deep dive with mathematicians}\label{sec:think-aloud}

To begin to understand the kinds of human play behaviour in the Gadget Game, we conducted a preliminary ``think aloud'' investigation on a curated subset of the problems with two mathematically-experienced participants, whom we refer to as \textbf{A} and~\textbf{B}. 

After completing the tutorial and digesting the rules, \textbf{A}'s monologue suggested that they were primarily using backwards reasoning including a ``subtasking'' strategy. That is, they would specify a simpler subgoal that they believed would be necessary or sufficient to solve the problem and then try to create a cell that achieved it. They then tended to speak about other gadgets in terms of their relation to the subgoal, abstracting away the complexity. For example, they stated that they ``needed to create a 7 in the bottom''. They then selected the next gadget to place based on its effect on the 7, ``This one takes the second of the purple'' (referring to a 7 in the second position of an existing purple cell).

Notably, when \textbf{A} decided to skip a level, after having been stuck for ten minutes, they explicitly stated that they would move to the next level with the intent of getting ``unstuck'' and eventually come back to that problem (``I am going to try a few more and see if that gives me an understanding''). Such statements add colour to when a participant skips a question and help us to understand persistence versus quitting~\citep{sukhov2023keep}: have they given up, or do they intend to move forwards and come back? 

Participant \textbf{B} displayed evidence of using a heuristic depth-first search, even explicitly saying ``I'm going to depth-first-search this'' at one point. They suggested that they had a heuristic when they remarked ``let's try this gadget first, since it seems simplest'', where ``simplest'' most likely meant ``led to the smallest number of choices in the next step''. When planning ahead, they often noted sources of complexity and expressed a desire to avoid them, ``I'm just going to have to hope I don't use any more grey''.

\begin{figure}
    \centering
    \includegraphics[width=0.95\linewidth]{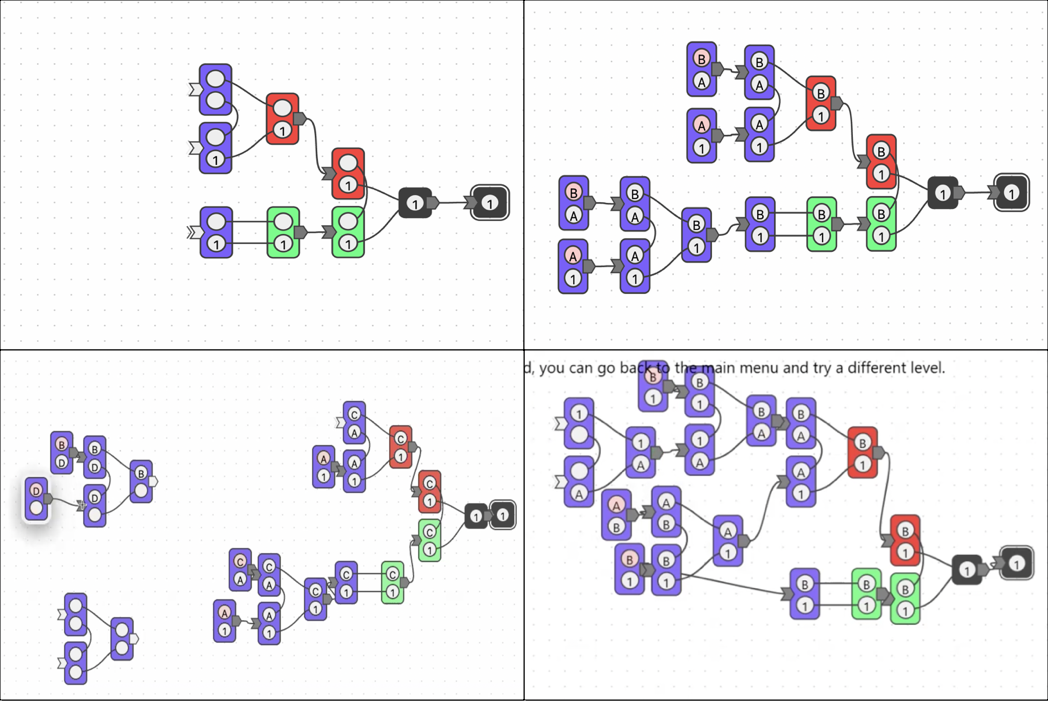}
    \caption{The level causing difficulties (top-left), its intended solution (top-right), and screenshots from \textbf{A} and \textbf{B}'s attempts (bottom-left and bottom-right).}
    \label{fig:dd2}
\end{figure}

One specific level caused issues for both participants, which we judged to be a case of functional fixedness. After performing some straightforward backwards reasoning, one is left with two branches containing blue gadgets to be matched, as shown in Figure \ref{fig:dd2}. The correct solution is to use a specific gadget corresponding to transitivity on the lower branch, so that both branches require the same inputs, and place the blue pink-slot gadgets on the remaining goals as on the right hand side. However, when \textbf{A} applied a transitivity gadget on the bottom branch, they immediately applied the same gadget on the top branch, missing a solution that was one move away. Similarly, \textbf{B} placed a gadget blocking the bottom branch and continued to expand the top branch, creating more complex and unsolvable goals in the top branch.

A notable difference between the participants was whether they preferred to think before making moves or to use the interface to aid their thought. In the earlier levels, \textbf{B} would often solve the problem in their head before placing any gadgets, apart from some obviously forced moves. By contrast, \textbf{A} would more quickly place gadgets and use the construction area to aid their thinking. As the cognitive load increased, \textbf{B} started using the construction area more, even remarking ``I'm just going to place these here to help me think'', but still seemed to think more before placing, and mostly connected the gadgets to confirm their thoughts. After the more complicated dependent gadgets were introduced, \textbf{A} would make invalid connections, while \textbf{B} would always check the validity of a connection before making it. When questioned afterwards, \textbf{A} explained that it was easier to try to connect the gadgets and receive instant feedback than to check which letters corresponded to which numbers. It was interesting that despite the apparent similarities between the participants (e.g., they were both highly experienced in mathematics), we saw two notably different problem solving strategies emerge. We look forward to future work in the Gadget Game in which we will try to understand better such differences in play and problem-solving style. 

\section{Conclusion and future work}\label{sec:discussion-future-work}
In this work, we have introduced the Gadget Game, a puzzle game for studying
mathematical reasoning. We described its rules, how mathematical problems are
translated into levels, and its mathematical properties, and we offered an
initial glimpse of human play through a think-aloud study with two
mathematically experienced participants, and observed the game is found engaging (cf. \Cref{subsec:enjoyment-assessment}).

Three features make the game useful well beyond this initial study: levels
obscure the meaning of the underlying problem, so prior knowledge plays
little role; every logical move a player makes is recorded; and levels can be
made unsolvable by design. We believe these features open up research
directions in several fields, of which we highlight four.

\begin{itemize}
    \item \textbf{Cognitive science.} The game makes it possible to study how
    people approach genuinely novel problems: the interplay between forward and
    backward search, how subgoals are chosen (cf.\ the subtasking observed in
    \cref{sec:think-aloud}), and how strategies are learned and transferred across related
    problems. Because players decide for themselves when to persist, skip, or
    return to a level, it also allows studying motivation and the experience of
    problem solving, from enjoyment to frustration. In forthcoming work, we
    intend to build computational models of play and to examine how they depend
    on mathematical expertise.

    \item \textbf{Automated theorem proving.} Every level is a set of Horn
    clauses, so the problem library can serve as a benchmark for automated
    solvers. We are particularly interested in comparing established provers,
    such as Vampire and the E prover, with search algorithms designed
    specifically for the game, and in comparing both with the solution paths
    humans take on the same problems.

    \item \textbf{Machine learning and AI.} Because the encoding obscures the
    original problem, levels are unlikely to be solvable by recall from
    training data. This makes them a good probe of how LLMs and other agents
    reason about novel problems, how they learn in-context across levels, and how their
    internal representations evolve while they reason. Unsolvable levels
    additionally test whether a model recognises that a problem cannot be
    solved and may be used to gauge persistence, an aspect that is also relevant
    to AI safety.

    \item \textbf{Education and human--AI interaction.} The game could help
    students develop better problem-solving strategies, and it offers a
    controlled setting for studying which hints are most helpful, including
    what support from an AI assistant people want and benefit from while
    retaining a sense of agency.
\end{itemize}

Common to all of these directions is the question of how to design problems
that are both enjoyable and informative, whether from first principles or by
translating mathematical statements. We believe, the Gadget Game offers a fertile ground for cross-disciplinary engagement across cognitive science, mathematics, education, and AI with a view to deepening our understanding of the remarkable feat that is mathematical reasoning in minds and machines. 

\section*{Acknowledgements}
We would like to thank Thomas Thevenon who has developed many improvements to the game UI, infrastructure and code base. We also thank Mirek Olšák who developed an early implementation of the game idea and Anand Rao Tadipatri who contributed the problem file parser. Finally, we thank our friends and the many visitors to maths outreach events at the Cambridge CMS whose playtesting and feedback shaped the game throughout its development.

\bibliographystyle{apacite}

\setlength{\bibleftmargin}{.125in}
\setlength{\bibindent}{-\bibleftmargin}

\bibliography{references}

\newpage
\section{Appendix}

\subsection*{Additional enjoyment assessment}\label{subsec:enjoyment-assessment}
\begin{figure}[h!]
    \centering
    \includegraphics[width=0.8\linewidth]{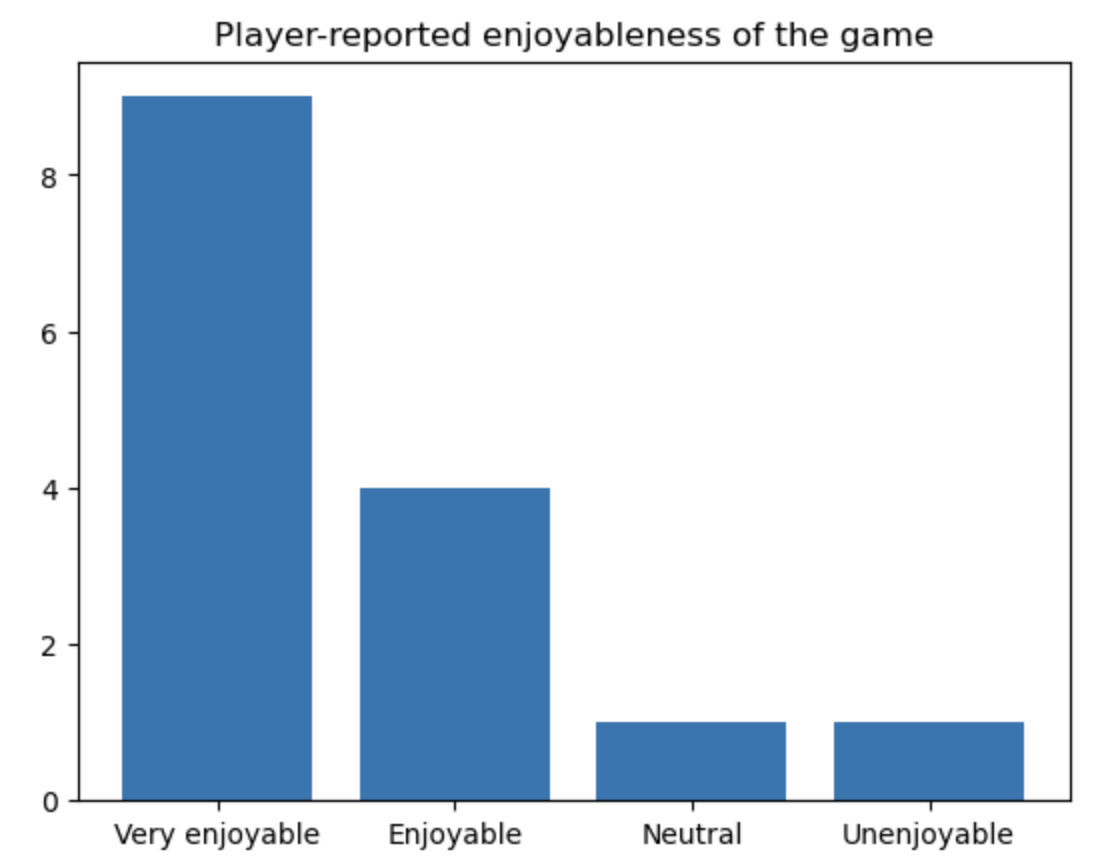}
    \caption{Post-survey enjoyment ratings from pilot run on Prolific.}
    \label{fig:enj-ratings}
\end{figure}

We also ran an early pilot study on Prolific ($N=16$) to begin to explore how people who may not have experience mathematical experience play in the games. While we are actively conducting more expansive experiments on play behaviour, we report their enjoyment ratings as an early sign that indeed, the Gadget Game is deemed enjoyable also by a wider audience than the mathematicians which we observed in the think-aloud experiment (cf. \Cref{fig:enj-ratings}). 

\end{document}